\documentclass[10pt,twocolumn,letterpaper]{article}

\usepackage[pagenumbers]{cvpr}

\usepackage{color}
\usepackage{soul}
\usepackage{multirow}
\usepackage{rotating}
\usepackage{amssymb}
\usepackage{amsmath}
\usepackage{xspace}

\usepackage{wrapfig}
\usepackage{multirow}
\usepackage{graphicx}
\usepackage[table,xcdraw]{xcolor}
\definecolor{turquoise}{cmyk}{0.65,0,0.1,0.1}
\definecolor{purple}{rgb}{0.65,0,0.65}
\definecolor{darkgreen}{rgb}{0.0, 0.8, 0.0}
\definecolor{darkred}{rgb}{0.5, 0.0, 0.0}
\definecolor{darkblue}{rgb}{0.0, 0.0, 0.5}
\definecolor{blue}{rgb}{0.0, 0.0, 1.0}

\newcommand{\erase}[1]{}

\newcommand{\hide}[1]{{}}

\usepackage{marginnote}

\newcommand{\name}{\textsc{PhenoGen}\xspace}

\newcommand{\dataset}{\textsc{4DMaize}\xspace}

\newcommand{\PF}{\textsc{PhenoFrame}\xspace}

\usepackage{enumitem}
\setlist[enumerate]{leftmargin=*}
\usepackage[export]{adjustbox}
\usepackage{cuted} 

\usepackage{microtype}

\renewcommand{\paragraph}[1]{\vspace{.5em}\noindent\textbf{#1.}}

\usepackage{soul}
\setuldepth{foobar}

\definecolor{cvprblue}{rgb}{0.21,0.49,0.74}
\usepackage[pagebackref,breaklinks,colorlinks,allcolors=cvprblue]{hyperref}

\def\paperID{27293} 
\def\confName{CVPR}
\def\confYear{2027}

\title{PhenoGen: Per-Genotype 4D Plant Generation from Reconstructed Plants}

\author{Jorge Vazquez\\
Purdue University\\
{\tt\small vazque81@purdue.edu}
\and
Alejandro Garcia\\
Purdue University\\
{\tt\small garc1296@purdue.edu}
\and
Zhongjie Ji\\
University of Nebraska-Lincoln\\
{\tt\small zji7@unl.edu}
\and
James Schnable\\
University of Nebraska-Lincoln\\
{\tt\small schnable@unl.edu}
\and
Bedrich Benes\\
Purdue University\\
{\tt\small bbenes@purdue.edu}
}

\begin{document}
\maketitle
\begin{strip}
\centering
\includegraphics[width=.9\linewidth]{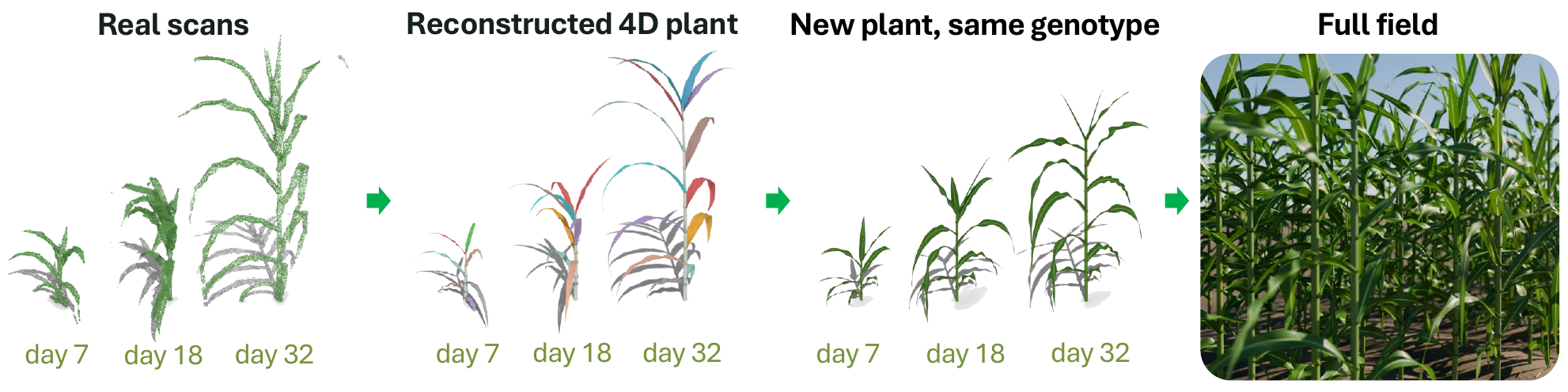}
\captionsetup{hypcap=false}
\captionof{figure}{\name takes a series of 3D point clouds of scanned growing maize from different genotypes, reconstructs them, and uses the reconstructed 4D plant to calibrate a synthetic data generator, allowing the generation of large datasets of new data.}
\captionsetup{hypcap=true}
\label{fig:teaser}
\end{strip}
\begin{abstract}
Modern plant phenotyping focuses on identifying genotypes that optimize yield across different environments. Plant scientists capture plant scans over time and measure traits to assess each genotype, which requires reconstructing the scans to measure traits accurately. However, the available real datasets are limited and lack labels, so synthetic datasets have previously helped fill this gap. But the developmental (4D) labeled data required to tune them is scarce. We introduce \name, a neuro-symbolic reconstruction approach that obtains procedural descriptors of plants over time, provides a labeled representation of the plant by design, and uses the reconstructed plants to fit a generator per genotype, so new plants of each measured genotype can be generated and grown. \name reconstructed 1.39 TB of raw data that represent $80$ growing plants. We used $60$ to fit our generator, and held out the remaining plants for evaluation. We tested our reconstruction on $104$ held-out plants from the MaizeField3D dataset, recovering $94\%$ (F1 $0.916$) of the leaves and measuring leaf length with a median error of $5.4$\, cm. Our generated plants rank the~$20$ genotypes on six traits as consistently as one real plant per genotype (Spearman $0.58$ vs.\ $0.51$) and preserve the direction of $96\%$ of clear genotype differences, on par with growth curves and learned generators ($0.57$-$0.62$), with heritability closest to real plants. They add realistic posture and leaf shape, bringing their scans closer to real plants than other baselines. We also grow each held-out plant again from its first scan. The regrown plant follows its real season as closely as another real plant of its genotype does ($0.96$ vs.\ $0.97$ in units of real spread).  We release the $80$-plant \dataset dataset in the \PF representation and our code at \url{https://github.com/JorgeAskur/PhenoGen}.
\end{abstract}

\vspace{-4mm}
\section{Introduction}\label{sec:intro}
\vspace{-1mm}
Plant phenotyping studies how a plant's genotype determines its shape and growth. There is a need for models that can reconstruct plant scans and predict plant growth over a season, but few datasets track plants over time with 3D-labeled leaves~\cite {schunck_pheno4d_2021}. More datasets like this would enable the development of reconstruction algorithms, Functional-Structural Plant Models (FSPMs), and experimentation under new environmental conditions with digital twins~\cite{pauli_digital_2026}. Synthetic data can fill this gap and has already been used to train neural models for plant phenotyping~\cite{ostermann_sorghum_2024, zarei_plantsegnet_2024}. In addition, procedural models have a long history in plant simulation~\cite{prusinkiewicz_algorithmic_1990}, and they can generate many plants of different species~\cite{pirk_modeling_2016} in an interpretable form that a plant scientist can edit. However, finding parameters that produce a valid procedural model remains an open problem. This causes a large sim2real gap. Learned generators, in contrast, fit observed samples and can copy their training plants instead of learning what a genotype does~\cite{meehan_non-parametric_2020, carlini_extracting_2023}. 

We introduce \name, a novel method that reconstructs real plants via inverse procedural modeling, learns per-genotype growth, and grows new plants of each genotype. Central to our approach is a hierarchical procedural representation, \PF~\cite{vazquez_phenoframe_2026}, learned from real-world data. \name reconstructed $80$ growing plants ($4$ plants from $20$ different genotypes, each scanned $47-61\times$ at different timepoints). We used $60$ to fit our generator, and held out the remaining plants for evaluation. Our experiments show that the reconstruction finds $94\%$ of the leaves on $104$ sealed MaizeField3D~\cite{kimara_maizefield3d_2026} plants not used for training. We evaluate the generator on the held-out replicate of each of $20$ genotypes, regrowing each held-out plant from its first scan.

When evaluating our generator, we argue that scoring how close each generated plant is to a real one rewards averaging, this is shown in our experiments, where a generator that always outputs the genotype's median plant is the closest of all (distance $0.74$ vs.\ $0.96$ for ours), yet produces no variation. We therefore judge generators at the genotype level, whether generated plants rank and separate the genotypes as real plants do, and whether they vary as much within a genotype. Generated plants rank the genotypes as consistently as real siblings ($0.58$ vs.\ $0.51$), on par with growth curves and learned generators ($0.57$-$0.62$), keeping $96\%$ of clear genotype differences, and following the held-out plant's season as closely as real siblings ($0.96$ vs.\ $0.97$), although varying less within a genotype ($0.83$ vs.\ $0.97$). Our contributions are (1) A plant reconstruction that converts scans into \PF procedural descriptors (neural networks propose leaves, and the procedural model is fitted to the scan). (2)~\name: A 4D plant generator with an L-system and developmental models fitted per genotype on reconstructed plants, validated at the genotype level (ranking, genotype differences, forecasting. Additionally, we showed that per-plant closeness rewards averaging. (3)~\dataset: $80$ maize plants of $20$ genotypes ($4{,}165$ scans) as procedural descriptors with tracked leaves.
\begin{figure*}[!h]
    \centering
    \includegraphics[width=0.8\linewidth]{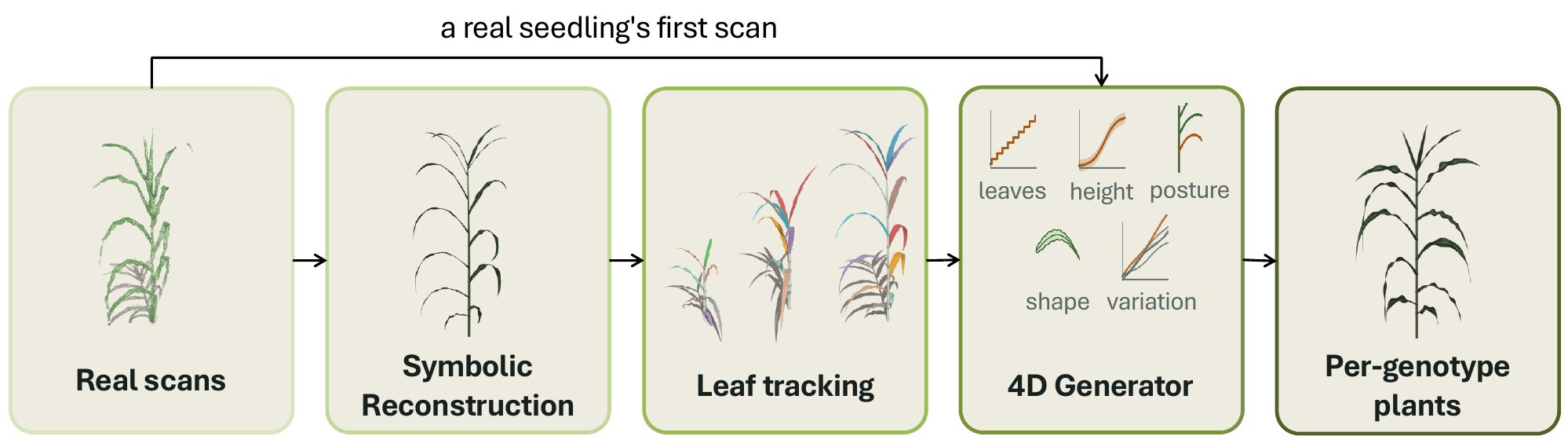}
    \caption{\name pipeline. Real scans of a growing plant are reconstructed into \PF descriptors (\Cref{sec:Reconstruction}) and merged into one 4D plant (\Cref{sec:Tracking}). The generator's parameters are set so that generated plants match the leaf tracks of that genotype's training plants in how fast leaves appear, how the plant gains height, how leaves open and droop as they age, and in how much plants of the genotype differ from one another (\Cref{sec:4DGen}) and grow new plants from a real seedling's first scan.}
    \label{fig:schema}
    \vspace{-3mm}
\end{figure*}
\vspace{-1mm}
\section{Related Work}
\vspace{-1mm}
\label{sec:RelatedWork}
\paragraph{Plant Modeling}
Procedural modeling creates realistic plants from a set of rules and is widely used to generate synthetic plant data, for example, with L-systems for many species~\cite{prusinkiewicz_algorithmic_1990}, including maize~\cite{fournier_3d_1998, fournier_adel-maize_1999, cieslak_l-system_2022}. However, scalability is limited because the rules and parameters require manual tuning and expert knowledge. Maize growth models have also been calibrated from measurements across developmental stages~\cite{guo2006greenlab}. Other approaches generate explicit 3D plant geometry over time from temperature-driven development or crop growth curves~\cite{qian2023coupled,braud2026archicrop}. Statistical models describe genetic differences and plant-level variation in the timing of successive leaf appearances~\cite{plancade2023phyllochron}.

Plant architecture can be represented by Multiscale Tree Graphs (MTGs)~\cite{godin_multiscale_1998} or the hierarchical \PF representation \cite{vazquez_phenoframe_2026}. Combined with physiological functions, these representations yield Functional-Structural Plant Models (FSPMs)~\cite{vos_functional-structural_2010, soualiou_functionalstructural_2021}, which enable plant digital twins for crop improvement~\cite{pauli_digital_2026}.

\paragraph{Plant data reconstruction and generation} Various methods have been developed for different input data. For single images, L-system-based methods have been used to infer branching structures~\cite{guo_inverse_2020} and to generate trees as they grow~\cite{wang_autoregressive_2025}. For multiple images, sorghum has been reconstructed by voxel carving~\cite{gaillard_voxel_2020}, while maize and soybean have been reconstructed through inverse procedural modeling from neural radiance fields~\cite{zhai_cropcraft_2024}. For 3D input data, such as point clouds, procedural rules have been inferred for trees~\cite{stava_inverse_2014} and plants~\cite{ghrer_learning_2026} with deep learning, also with large language models~\cite{hadadi_floraforge_2026} and vision-language models~\cite{hadadi2026visionlanguagemodelvlmbasedpipeline}, parametric models have been learned for soybean~\cite{cheng_demeter_2025} and single leaves~\cite{yang_neuraleaf_2025} and lastly labeled leaf point clouds have been generated from the skeletons of real leaves~\cite{roggiolani_generation_2025}. 

Other methods have made real or procedural plant point clouds realistic by diffusion~\cite{hartley_plantdreamer_2025}, while other work has focused on obtaining real field-grown data and labeling its point clouds~\cite{kimara_maizefield3d_2026}. In addition, hand-built procedural models generate synthetic data for soybean fields~\cite{cieslak_generating_2024}, rosette plants~\cite{ubbens_use_2018}, and trees from learned L-systems~\cite{lee_latent_2023}.

Fewer works follow plants over time, and most focus on point clouds over time. Pheno4D provides point clouds of maize and tomato plants scanned on consecutive days, with leaf labels kept across days~\cite{schunck_pheno4d_2021}, Chebrolu~\etal register scans of the same plant across days~\cite{chebrolu_registration_2021}, and Mittal~\etal provide complete plant point clouds over time~\cite{mittal_denoising-aware_2026}. Neural fields~\cite{gajardo_growfields_2026} and Riemannian growth fields~\cite{kuo_structure-aware_2026} go further by recovering a plant's continuous growth between scans, including organs that appear in between. These two methods represent only observed plants, neither approach generates new plants or models genotype differences. 4D generators in vision animate objects from text or video~\cite{ling_align_2024, jiang_consistent4d_2024} with no measured growth, and genomic prediction maps genetic markers to traits~\cite{meuwissen_prediction_2001}, also through crop models~\cite{technow_integrating_2015}, but not to 3D plants over time.

\paragraph{Evaluating plant generators}
Generative models of images and shapes are usually scored as sets in a feature space: by the Fr\'echet distance between real and generated feature statistics~\cite{heusel_gans_2017}, and for point clouds~\cite{shu_3d_2019} by minimum matching distance, coverage, and 1-nearest-neighbor accuracy~\cite{achlioptas_learning_2018, yang_pointflow_2019}. Precision and recall separate realism from variety~\cite{kynkaanniemi_improved_2019}, and authenticity tests whether a sample is new rather than a copy~\cite{alaa_how_2022}, which matters because learned generators can reproduce their training samples~\cite{meehan_non-parametric_2020, carlini_extracting_2023}. Classifier two-sample tests ask whether real and generated samples can be told apart~\cite{lopez-paz_revisiting_2017}, and the classification accuracy score trains on generated samples and tests on real ones~\cite{ravuri_classification_2019}. These measures can disagree, and none suffices alone~\cite{theis_note_2016}.

Plant reconstruction and 4D plant models are often validated one plant at a time, either by Chamfer distance to the scans~\cite{kuo_structure-aware_2026}, leaf-tip trajectories against annotations~\cite{gajardo_growfields_2026}, or by leaves matched at an IoU threshold~\cite{hadadi2026visionlanguagemodelvlmbasedpipeline}. Plant scientists ask how much of a trait's variance lies between genotypes, measured as broad-sense heritability~\cite{falconer_introduction_1996}.
\vspace{-1mm}
\section{Data}
\label{sec:data}
\vspace{-1mm}
We used 1.39 TB of raw data in the form of multi-view images of~$80$ maize plants of~$20$ genotypes, scanned $47-61\times$ from seedling to tassel ($4{,}165$ scans) at a greenhouse phenotyping facility. A genotype is a genetically distinct maize line, while its replicates are plants with the same genes that differ only in environment and chance. Each genotype has $4$ replicates; we use $3$ for training and hold out the last for evaluation. The reconstructed plants in the \PF representation make up the \dataset dataset.  We run voxel carving reconstruction on each scan to obtain a 3D scan from the rig's $10$ side cameras~\cite{gaillard_voxel_2020}. These plants train the reconstruction and calibrate the generator, and we release a \PF descriptor for each plant and day. To evaluate the reconstruction, we use MaizeField3D~\cite{kimara_maizefield3d_2026}, $520$ field-grown maize plants with per-leaf labels, split $80$/$20$ into a validation set and a sealed test set.
\vspace{-1mm}
\section{\name}
\vspace{-1mm}
For a plant $p$ of genotype $g$ scanned on times $t_1, \dots, t_M$, our neuro-symbolic reconstruction turns a 3D scan $\mathcal{P}$ into a \PF descriptor $\theta_{p,t} \in \mathcal{D}$ (\Cref{sec:ProceduralRepresentation,sec:Reconstruction}), and tracking links the leaves of successive scans into one sequence $\Theta_p = (\theta_{p,t})_t$ with stable leaf identities (\cref{sec:Tracking}). The 4D generator samples $\Theta \sim G(g, s, z)$, where $s$ is the first descriptor of a real seedling of $g$ and $z$ is a random seed that fixes every random draw (\cref{sec:4DGen}). The goal is genotype-level generation, with generated plants matching each genotype's real means and spread over time on six traits: top attachment height, leaf count, leaf length, droop, leaf angle, and width.

\subsection{Procedural plant description}
\label{sec:ProceduralRepresentation}
\begin{figure}[t]
    \centering
    \includegraphics[width=\linewidth]{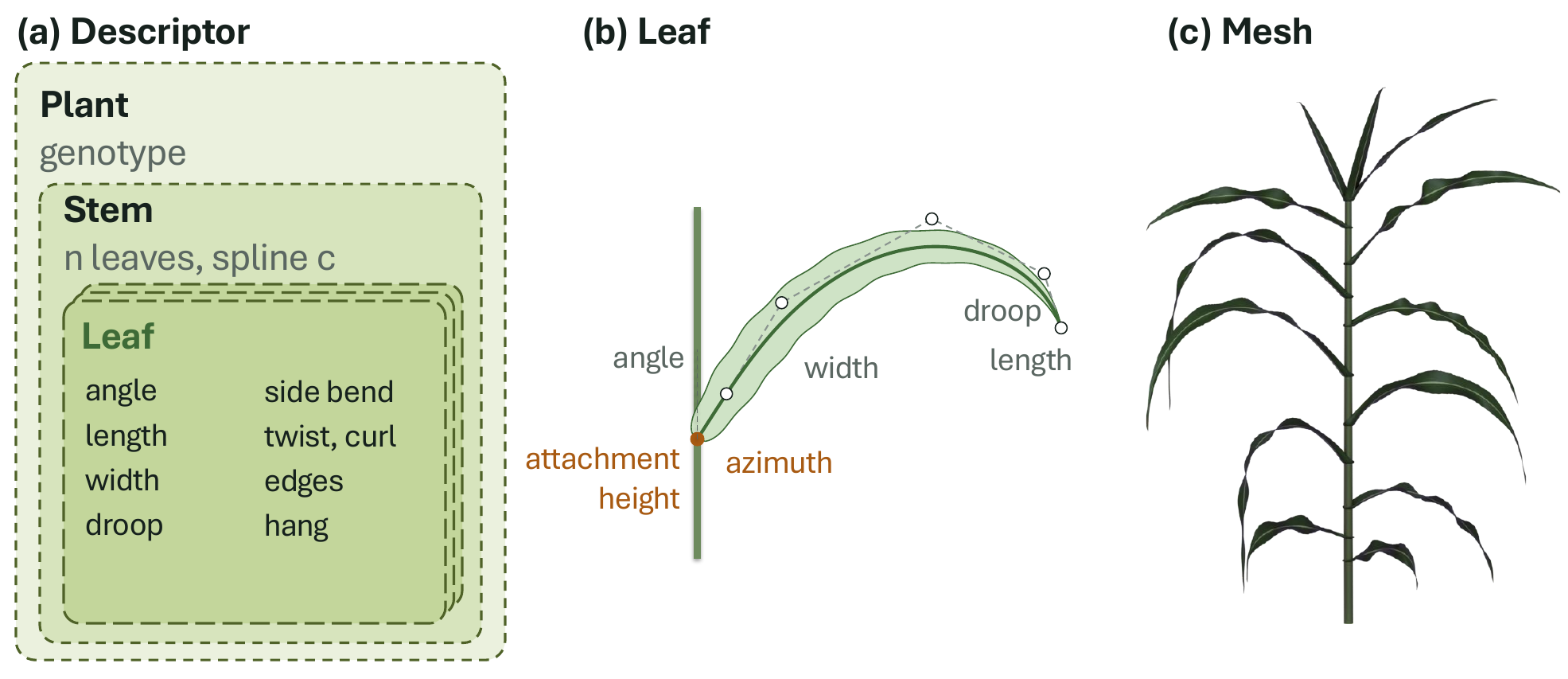}
    \caption{The \PF descriptor. (a) A plant is a stem spline with $n$ leaves, each with its own parameters $\ell_k$. (b) A leaf's B-spline control points (dots) give the midrib $C_k$, and the width and edge parameters define the edges $C^L_k$ and $C^R_k$, which build the blade. (c) The resulting mesh.}
    \label{fig:ProceduralModel}
    \vspace{-3mm}
\end{figure}

\vspace{-1mm}
A \PF descriptor~\cite{vazquez_phenoframe_2026} $\theta = (c, \ell_1, \dots, \ell_n)$ holds the control points $c$ of a stem spline and a parameter vector~$\ell_k$ for each leaf $k$ (\cref{fig:ProceduralModel}). Each leaf attaches to the stem spline, and its parameters define B-spline control points that de Boor's algorithm~\cite{de_boor_calculating_1972} evaluates to the midrib curve~$C_k$, while its width and edge parameters define the edge curves~$C^L_k$ and~$C^R_k$. 
\subsection{Neuro-symbolic reconstruction}
\label{sec:Reconstruction}
\begin{figure}[t]
    \centering
    \includegraphics[width=\linewidth]{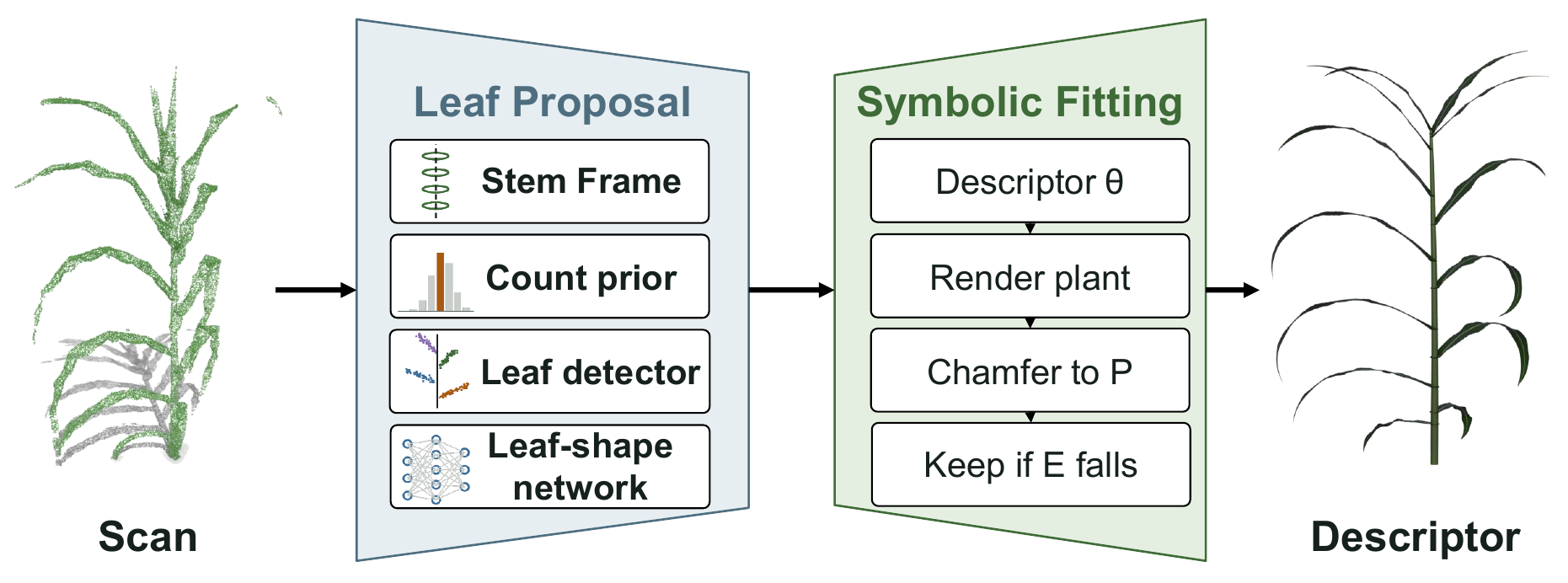}
    \caption{Neuro-symbolic reconstruction. Learned networks propose (blue) the stem frame, a leaf-count distribution $p_\psi$, each leaf's attachment, and its initial shape. The procedural model decides (green): for each leaf count near the most likely one, the descriptor is rendered, carved as the rig carves a scan, and compared with the scan using truncated Chamfer distance.}
    \vspace{-3mm}
    \label{fig:Reconstruction}
\end{figure}

\vspace{-1mm}
Neural networks propose the leaf count, each leaf's attachment, and its starting shape, then the procedural model fits the descriptor to a 3D scan $\mathcal{P}$, keeping only the changes that improve the fit (\cref{fig:Reconstruction}):
\begin{equation}
\begin{split}
\hat{\theta} = \arg\min_{n \in N(P)} \min_{\theta \in \mathcal{D}_n} \; & \mathrm{CD}_{\tau}\big(H(R(\theta)),\, P\big) \\
& - \lambda \log p_{\psi}(n \mid P),
\end{split}
\label{eq:recon}
\end{equation}
where $R$ renders $\theta$ to a mesh and $H$ scans that mesh's hull as the rig does, so the model is compared to the scan as the rig would see it. $\mathrm{CD}_{\tau}$ is the symmetric Chamfer distance in mm, searched over yaw, with each nearest-neighbor distance truncated at $\tau = 10$\,cm; $p_{\psi}$ is the leaf-count distribution of the count prior below, $\lambda = 0.25$\,mm, $\mathcal{D}_n$ is the set of descriptors with $n$ leaves, and $N(P) = \{n^* - 2, \dots, n^* + 2\}$ with $n^* = \arg\max_n p_{\psi}(n \mid P)$.

\paragraph{Leaf proposal} The stem frame comes from the scan's sheath rings, allowing up to $45^\circ$ of lean. A count prior and a PointNet~\cite{qi_pointnet_2017} backbone with a Transformer decoder predict~$32$ ordered leaf slots, each visible, occluded, or absent. A DGCNN~\cite{wang_dynamic_2019} leaf detector finds leaves one at a time: a seed head scores points on leaves not yet explained, a mask head marks the leaf through the most confident seed, and the rollout repeats until no seed remains; each detected leaf gives an attachment height and azimuth. A small PointNet, the leaf-shape network, reads each leaf's starting angle, droopiness, droop exponent, and side bend from its own points. They are trained on synthetic \PF plants and real greenhouse scans of~$12$ of the~$20$ genotypes with skeleton-based labels, none held out or from MaizeField3D.

\paragraph{Symbolic fitting} For each candidate count $n$, leaves are placed on the detected attachments, and the objective of \cref{eq:recon} is minimized block-coordinate, leaf by leaf, from the proposed shapes. Droopiness, droop exponent, and side bend stay within $3$ SD of traced real leaves, and we keep a move only if the objective falls by at least $0.25$\,mm. Leaf birth and duplicate-leaf removal are accept-or-reject moves on the same objective.

\subsection{Leaf tracking over time}
\label{sec:Tracking}
\vspace{-1mm}
Tracking turns a plant's reconstructions into one 4D sequence with stable leaf identities. Each track keeps its attachment height and rate of rise, azimuth, and log length, and the leaves of each new scan are linked to the tracks by a linear assignment with cost:
\begin{equation}
C_{ij} = \sum_{m \in \{\mathrm{height},\, \mathrm{azimuth},\, \mathrm{tip}\}} \left(\frac{\Delta_{m,ij}}{\sigma_m}\right)^{2},
\label{eq:assign}
\end{equation}
plus a gap cost for each unmatched leaf, where $\Delta_{m,ij}$ is the difference in height, azimuth, and tip position relative to the attachment, and $\sigma_m$ is the measurement noise. Tracks seen in fewer than three scans, or in under $30\%$ of the scans between their first and last sighting, are dropped, so a scan that misses a kept track receives the track's estimate. A single reading is noisy, so each trait $y$ of track $k$ is modeled over the leaf's life as:
\begin{equation}
y_k(t) = \mu\big(a_k(t), \nu_k, f_k\big) + b_k + \eta_k(t) + w_k(t) + \varepsilon_{k,t},
\label{eq:timemodel}
\end{equation}
with a mean curve $\mu$ in leaf age $a$ that depends on the leaf's relative stem position $\nu_k$ and on a flag $f_k$ for leaves present at the first scan. $b_k \sim \mathcal{N}(0, \sigma_b^2)$ is the leaf's lasting difference from the mean, $\eta_k$ is an Ornstein--Uhlenbeck deviation that fades over a few days, $w_k$ is a random walk from first sighting, and $\varepsilon_{k,t}$ is Student-$t$ measurement noise fitted by EM, so that a wild reading counts little. Each trait takes its posterior mean, heights are made non-decreasing and the stem rebuilt, so a dropped leaf does not move those above.
\subsection{4D generator}
\label{sec:4DGen}
\vspace{-1mm}
\begin{figure}[t]
    \centering
    \includegraphics[width=0.9\linewidth]{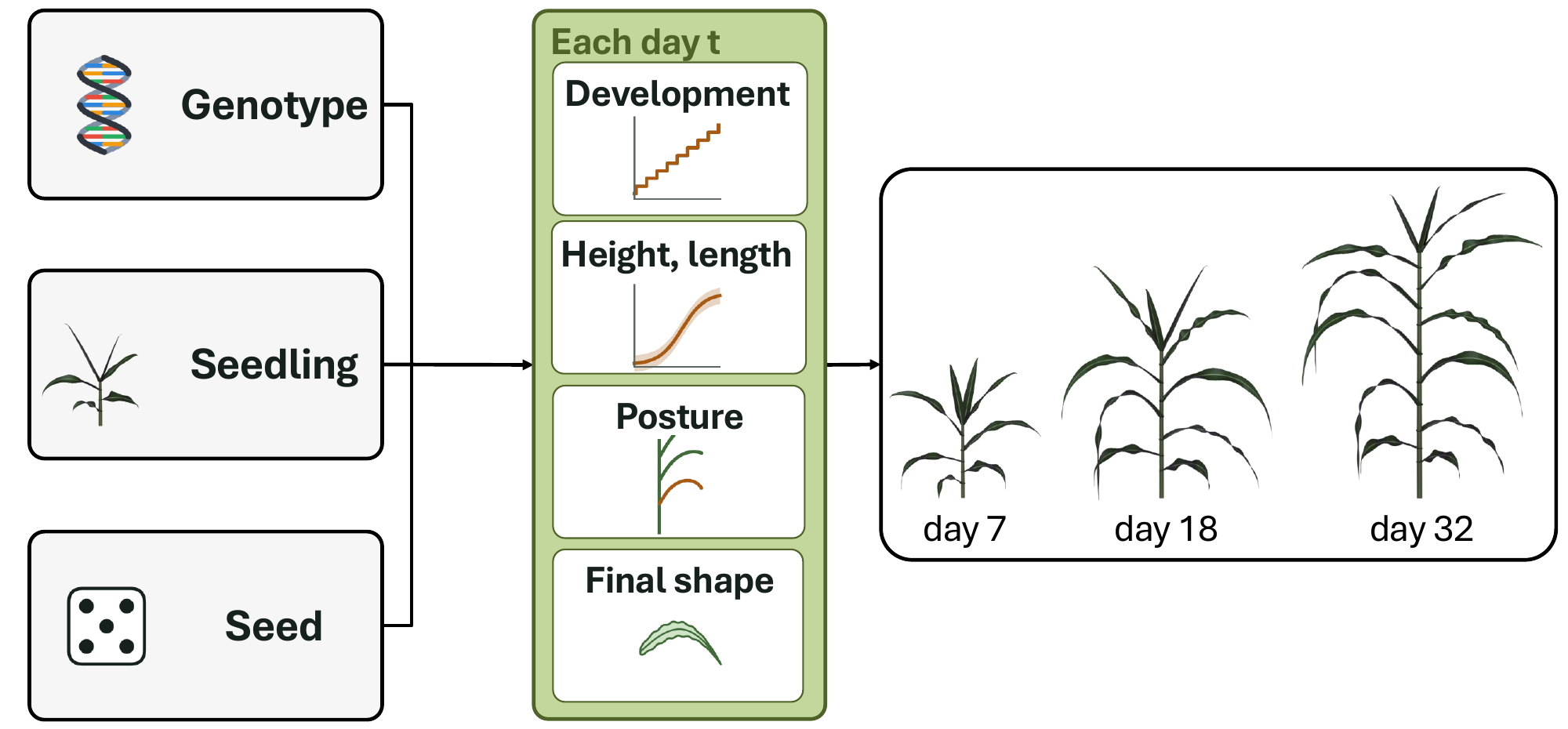}
    \caption{The 4D generator. A genotype key selects parameters fitted on the training plants' leaf tracks, a real seedling's first descriptor $s$ starts the plant, and a seed $z$ fixes its random draws. Each day, the plant passes through development, height and length, posture, and final shape, and yields a \PF descriptor, the leaf tracks, a mesh, and a virtual scan.}
    \label{fig:GeneratorSchema}
    \vspace{-3mm}
\end{figure}
Our generator grows a new plant $p$ of genotype $g$ from the first descriptor $s$ of one of $g$'s training seedlings, over that seedling's scan days (\cref{fig:GeneratorSchema}). A genotype is not predicted from genetic data, it selects parameters fitted on its training plants. An L-system decides when leaves appear, models fitted per genotype set height, size, and posture, and leaf shapes traced on the facility's side photos set each leaf's final form.

We initialize a parametric L-system from the reconstructed seedling. A manually specified rule produces one internode and one leaf:
\begin{equation}
\label{eq:lsystem}
A(r,b)\rightarrow I(r)\,[L(r)]\,A(r+1,b-1), \qquad b>0.    
\end{equation}
Here, $A$ is the apex, $r$ is the next organ rank, $b$ is the remaining phytomer budget (from the fitted phytomer count), $I$ is an internode, and $L$ is its attached leaf. The rule fires at fitted, rank-dependent emission times. The grammar is shared across genotypes, while its numerical parameters are genotype-specific. Subsequent fitted stages determine height, leaf size, posture, and final shape.

\subsubsection{Growing a plant}
\label{sec:Growing}
Each day, the plant goes through four stages:
\begin{enumerate}
\vspace{-2mm}
\item \textbf{Development.} The L-system $\Lambda$, refit per genotype, sets the number of leaves attached on day $t$, $V_t = \Lambda_t(\omega_g,\, \kappa_g e^{-u_{\mathrm{rate}}})$, and the lowest attachment, from its parameters $\omega_g$ and the leaf appearance rate $\kappa_g$ adjusted by the plant's random speed $u_{\mathrm{rate}}$. The lower leaves of the canopy are shed first, on a per-genotype schedule. \vspace{-3mm}

\item \textbf{Height and length.} The top attachment follows the genotype's height curve $h_g$, stretched by the plant's random factor, drawn from the plant's random seed $z$: $\mathrm{top}(t) = \mathrm{top}(0) + (h_g(t) - h_g(0))\, e^{u_h}$. Leaves below it are spaced by the real gaps per rank from the top and growth stage. Leaf length is $L_k = \Psi(\nu_k)\, \alpha_g\, e^{u_{\mathrm{len}} + b_{\mathrm{len},k}}$, with a profile $\Psi$ over stem position, the genotype's scale~$\alpha_g$, and its unique random plant $u_h$ and leaf $b_{\mathrm{len},k}$ factors. \vspace{-3mm}

\item \textbf{Posture.} Each leaf grows, opens, and droops over its life. Each posture trait $y$ (leaf angle, droop, droop exponent, side bend, and width) follows:
\begin{equation}
\begin{split}
y_k(t) = {} & \mu_y\big(a_k(t), \nu_k, f_k\big) + b_{y,k} + \eta_{y,k}(t) \\
& + o_y(r_k, \mathrm{st}) + \gamma_y\, o_{y,g}(\mathrm{st}) + u_{y,p}.
\end{split}
\label{eq:posture}
\end{equation}
The first three terms are the over-time model of \cref{eq:timemodel}, with sizes fitted on the tracked leaves; $o_y(r_k, \mathrm{st})$ is an offset shared by all genotypes, by rank from the top $r_k$ and growth stage $\mathrm{st}$; $o_{y,g}$ is the genotype's own offset, scaled by $\gamma_y$ (\cref{sec:GenotypeFitting}); and $u_{y,p}$ is the plant's random difference (\cref{sec:PlantVariation}). \vspace{-3mm}

\item \textbf{Final shaping.} Each leaf below the top two has its shape parameters linearly blended towards a final shape drawn jointly from leaves of the same genotype and rank traced automatically on the training plants' side photos. \end{enumerate}

\subsubsection{Genotype fitting}
\label{sec:GenotypeFitting}
We fit each part to the leaf tracks of the $60$ training plants. CMA-ES~\cite{hansen_completely_2001} fits $22$ of the $37$ L-system coefficients per genotype to top height, leaf count, and leaf length versus height; it then adjusts the timing of leaf emergence until the leaves gained in three time windows match. 

The height curve, gap table, and length profile are training means by day, rank, and stage. The posture and size offsets $o$ are corrected for bias over three rounds of regrowing the training seedlings, $o \leftarrow o + (\bar{m}_{\mathrm{real}} - \bar{m}_{\mathrm{gen}})$, where $\bar{m}$ is a trait's mean. With only three training plants per genotype, part of the spread between genotype offsets is sampling noise, so each genotype offset is shrunk by $\gamma_y = \max(0, (V_y - N_y)/V_y)$, where $V_y$ is the observed variance of the genotype offsets and $N_y$ is the part expected from sampling noise alone. Shrinkage and the parts shared by all genotypes pull the genotypes together, so a last step moves each genotype's generated mean curves of top height, leaf length, width, angle, and droop onto those of its training plants, and adds the training plants' extra within-genotype spread, lasting for size and drifting for posture (\cref{Supp:Generator}).

\subsubsection{Plant-to-plant variation}
\label{sec:PlantVariation}
Each plant draws its random differences once from its random seed~$z$, to obtain a vector of parameters $\mathcal{Q}$, where it defines scales for leaf length, spacing, appearance rate, and height; offsets for width, angle, droop, and droop exponent; and its leaf-row angle, leaf-loss timing, and photo shapes. The same random seed therefore gives the same differences under any genotype. Different seedlings already vary, so each draw adds only the variation that real replicates show beyond the seedling's own. The spread~$\sigma_i$ of draw~$i$ is solved by least squares over traits and stages of the training plants:
\begin{equation}
s^2_{\mathrm{real}} \approx r + \textstyle\sum_i \beta_i^2 \sigma_i^2,
\label{eq:spread}
\end{equation}
where $s^2_{\mathrm{real}}$ is a trait's real within-genotype variance, and the slope $\beta_i$ on draw $i$ and the variance $r$ left without draws are regressed over generated plants. The drawn parameters in~$\mathcal{Q}$ stay fixed over a season, so a generated plant that starts taller or droopier than its genotype’s mean stays so all season, whereas real plants drift more (\cref{sec:GenotypeEval}). Because a genotype only selects the parameters, genotypes can be blended (\cref{Supp:IdeotypeEval}).
\vspace{-1mm}
\section{Experiments}
\label{sec:Experiments}
\vspace{-1mm}
We test the reconstruction on leaf identification (\cref{sec:ReconstructionEval}), the generator plant by plant (\cref{sec:GrowthEval}) and genotype by genotype (\cref{sec:GenotypeEval}), and both by ablation (\cref{sec:Ablations}).
\subsection{Evaluation protocol}
\label{sec:EvaluationProtocol}
\vspace{-1mm}
A virtual scanner replicates the facility's camera rig and voxelization, so generated plants get scans and reconstructions as real ones do, and reconstruction errors affect both alike. We evaluate reconstruction on $104$ sealed MaizeField3D~\cite{kimara_maizefield3d_2026} plants ($1{,}112$ labeled leaves), while the other $416$ were used only for development and validation (\cref{sec:data}). The generator is fitted on replicates $1$-$3$ of the $20$ genotypes ($60$~plants) and evaluated on the held-out replicate $4$. Intervals are paired $95\%$ bootstraps over plants ($2{,}000$ draws) or genotypes ($1{,}000$).
\begin{figure*}[t]
    \centering
    \includegraphics[width=0.8\textwidth]{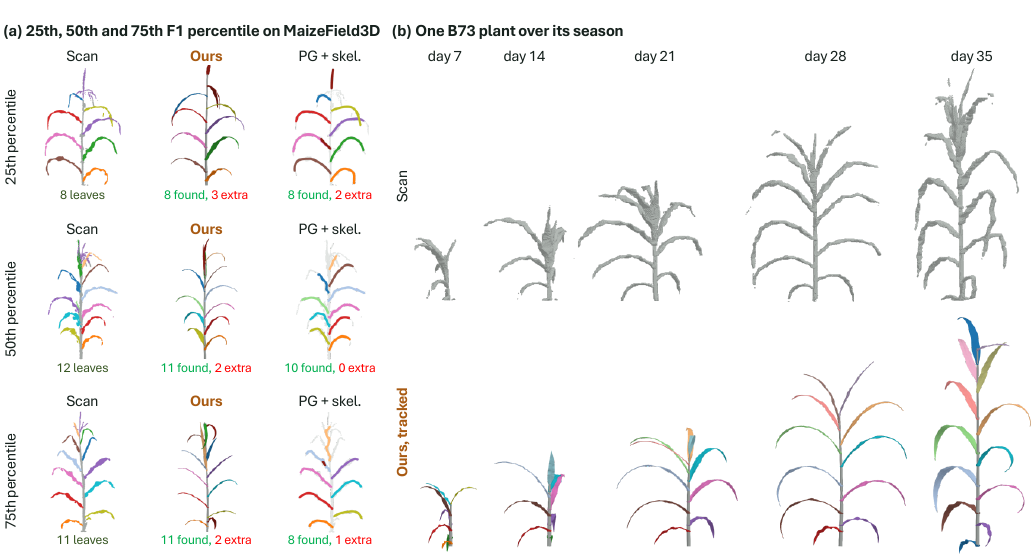}
    \caption{Reconstruction results. (a) MaizeField3D plants: labeled scan, ours, and PointGroup + skeleton. (A leaf is colored to match its label, while unmatched leaves are dark red.) (b) One facility plant over its season: scan and our tracked reconstruction, one color per leaf.}
    \label{fig:recon_results}
    \vspace{-3mm}
\end{figure*}
\subsection{Reconstruction accuracy}
\label{sec:ReconstructionEval}
\vspace{-1mm}
The symbolic fit turns a scan into an editable descriptor with whole-leaf measurements, which we use to fit the generator. We test it by leaf identification, since a missed, merged, or invented leaf greatly affects geometric distances.

Each sealed plant is reconstructed from its raw $100$k-point cloud alone. The labels come from MaizeField3D's segmented point cloud, which is sampled separately from the raw one and read only for scoring. We consider each label color with at least $0.1\%$ of the points as one labeled leaf, and the stalk label, which also covers the tassel, as not a leaf. Each predicted leaf is rendered from its descriptor and sampled at $3{,}000$ surface points, while a baseline's leaf is its set of points. The distance between a predicted and a labeled leaf is the median distance from the labeled leaf's points to the nearest predicted point. Leaves are matched one-to-one by the Hungarian algorithm on this distance, and a pair counts only if the distance is below $75$\,mm. 

We report recall, precision, F1, and the count error. Since \PF does not model the tassel, we remove the tassel for every method (unmatched leaves in the tassel region, as given by the tassel labels, are not counted). Baselines are our reconstruction's own proposal network, PointGroup~\cite{jiang_pointgroup_2020}, PointGroup skeletonized by Laplacian contraction~\cite{cao_point_2010}, and a whole-plant skeleton.
\begin{table}[h]
\centering
\footnotesize
\setlength{\tabcolsep}{3pt}
\begin{adjustbox}{max width=\columnwidth}
\begin{tabular}{lcccc}
\toprule
Method & Rec.\ (\%) & Prec.\ (\%) & F1 & Count \\
\midrule
NeuroSymRec (ours) & $\mathbf{94.2}$ & $89.3$ & $0.916$ & $+0.59$ \\
Ours, proposal network & $93.5$ & $93.9$ & $\mathbf{0.937}$ & $\mathbf{-0.04}$ \\
\midrule
PointGroup & $85.1$ & $\mathbf{95.3}$ & $0.899$ & $-1.14$ \\
PointGroup + skel.\ (ext.) & $83.5$ & $94.2$ & $0.886$ & $-1.21$ \\
Plant skeleton & $89.9$ & $91.3$ & $0.906$ & $-0.16$ \\
\bottomrule
\end{tabular}
\end{adjustbox}
\caption{Leaf identification on the sealed MaizeField3D test ($75$\,mm; \textbf{best} in bold).}
\label{tab:sealed}
\vspace{-3mm}
\end{table}

Our method finds $94.2\%$ of the sealed leaves (\cref{tab:sealed,fig:recon_results}), more than any baseline, at $89.3\%$ precision (F1 $0.916$), and its proposal network alone gives the best F1 ($0.937$) and count error ($-0.04$), ahead of PointGroup ($0.899$), its skeletonized pipeline ($0.886$), and the plant skeleton ($0.906$). The full method is stable across seeds (F1 $0.917 \pm 0.003$ over three seeds) and matches validation ($0.918$).

Fitting costs $0.02$ F1 against our leaf proposal network, but unlike it, the full method measures leaves. Length is off by $54$\,mm, compared with $70$\,mm for the PointGroup skeletonized pipeline and $121$\,mm for our detector's points, while skeletons follow the midrib more closely for angles and tip drop (\cref{tab:traits}). On $60$ synthetic scans where the full plant is known, it misses $7\%$ of the leaves and adds $1.6$ per scan, while its Chamfer distance ($17.0$\,mm) exceeds the scan's own ($8.7$\,mm; \cref{Supp:ReconEval}).

\subsection{Realistic growth}\label{sec:GrowthEval}
\vspace{-1mm}
\begin{figure*}[!h]
    \centering
    \includegraphics[width=0.8\textwidth]{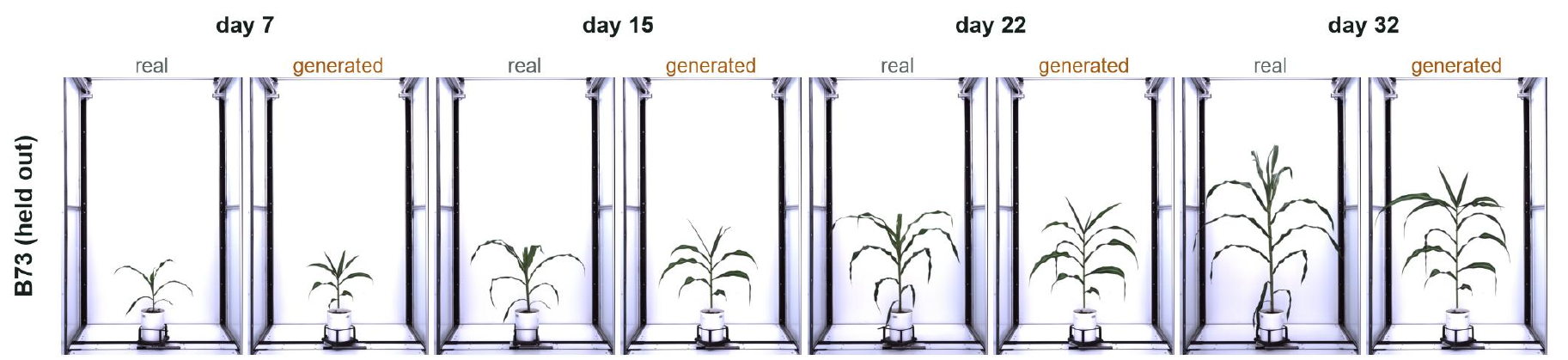}
    \caption{Real vs.\ generated over the season: a held-out B73 plant and the plant the generator grows from its first scan alone, in the rig's side view.}
    \label{fig:RealvsGen}
    \vspace{-3mm}
\end{figure*}
As plant scientists do, we compare plants leaf by leaf by their traits~\cite{das_choudhury_holistic_2018}. Two plants are compared on~$10$ days spread evenly over the part of the season before tasseling, each on its nearest scan. Each day, the visible leaves are paired by rank from the top, and a pair costs the mean across seven traits $\mathcal{K}$ (attachment height, length, width, angle, droop, droop exponent, and side bend) of the absolute difference divided by the trait's robust spread over real leaves, so that every trait counts in the same units.

We define the following metrics to evaluate the generated plants: \textit{Regrowth} is the distance from a held-out plant, regrown from its first scan, to its real season; \textit{Variety} is the distance between two new plants of a genotype; \textit{Newness} is the distance from a new plant to the nearest training plant; and \textit{Recognition} is the plant-day accuracy on held-out real plants of genotype classifiers trained on a set's new plants. \textit{Scan realism} is the Fr\'echet distance (FD) to all $975$ real held-out scans in the features of a frozen leaf detector. The distance between two real plants of a genotype ($0.97$) gives its scale, since real plants differ that much, and a set that averages plants can come closer than any real plant, so distance is read together with variety and newness.
 
We compare against six generators fitted on the same~$60$ plants: two learned (a neural sequence model, a diffusion model), three fitted plant models (logistic growth curves, CropCraft~\cite{zhai_cropcraft_2024}, Demeter~\cite{cheng_demeter_2025}), and the hand-built L-system our generator starts from.
\begin{table}[h]
\centering
\footnotesize
\setlength{\tabcolsep}{3pt}
\begin{adjustbox}{max width=\columnwidth}
\begin{tabular}{lccccc}
\toprule
Generator & $\Delta$Dist. & $\Delta$Variety & $\Delta$Newness & $\Delta$Rec.\ (pp) & FD \\
\midrule
Ours & $\mathbf{0.01}$ & $0.14$ & $0.01$ & $8$ & $\mathbf{11.4}$ \\
Neural sequence & $0.13$ & $0.19$ & $0.13$ & $13$ & $18.0$ \\
Diffusion model & $0.17$ & $0.30$ & $0.45$ & $\mathbf{1}$ & $15.1$ \\
\midrule
Growth curves & $0.02$ & $0.15$ & $\mathbf{0.00}$ & $10$ & $22.3$ \\
CropCraft & $0.71$ & $0.14$ & $0.52$ & $35$ & $36.1$ \\
Demeter & $0.90$ & $\mathbf{0.10}$ & $0.49$ & $20$ & $27.3$ \\
L-system & $0.66$ & $0.19$ & $0.72$ & $31$ & $18.6$ \\
\midrule
Real plants (reference) & $0.97$ & $0.97$ & $0.89$ & $42\%$ & $9.5$ \\
\bottomrule
\end{tabular}
\end{adjustbox}
\caption{Generators on the $20$ held-out plants. $\Delta$: absolute difference from real plants (last row); FD to real scans; the reference FD is that of our reconstructions of the real plants (real siblings: $1.6$). \textbf{Best} in bold.}
\label{tab:generator}
\vspace{-3mm}
\end{table}

A regrown held-out plant is $0.96$ from its real season, against $0.97$ for a real sibling (\cref{tab:generator,fig:RealvsGen}), with variety and newness near the real values ($0.83$ and $0.90$, against $0.97$ and $0.89$). Closeness alone is not enough: replaying the genotype's median plant comes closer ($0.74$) but has little variety ($0.32$; \cref{Supp:Replay}). The diffusion model is recognized best ($41\%$; real plants $42\%$, ours $34\%$), but its plants stay near the training plants (newness $0.44$), while CropCraft, Demeter, and the L-system are farthest from real plants ($1.63$-$1.87$) and least recognized ($7$-$22\%$). As scans, our plants are as close to real as our reconstructions of the real plants (FD $11.4$ vs.\ $9.5$; difference $+1.9$, CI $[-2.5, +7.5]$) and significantly closer than every baseline, except for the diffusion model ($15.1$; $+3.7$, CI $[-1.3, +7.7]$; \cref{Supp:Baselines}). All generators share the \PF mesh and virtual scanner, whose gap shows in our reconstructions ($9.5$; siblings $1.6$), and the order holds in learning-free features (ours $49$, diffusion $73$, others $87$-$396$, siblings $29$; \cref{Supp:Baselines}).

\subsection{Identifiable genotypes and forecasting}
\label{sec:GenotypeEval}
\vspace{-1mm}
Breeders choose genotypes by how they differ, \eg, in height or leaf size. This is measured by heritability~\cite{falconer_introduction_1996}, the share of variation due to genotype; in addition, plant scientists compare trait means over time~\cite{das_choudhury_holistic_2018}. We therefore generate $20$ new plants per genotype and compare them with the held-out plants on the six traits every $3$ days from day $3$ to $36$. \textit{Rank} is the Spearman correlation over genotypes of generated and held-out genotype means; \textit{Sign} the share of clear genotype differences (above twice their standard error) that keep their sign, and \textit{Size} their generated-to-real slope; the \textit{Between-genotype share} the part of variance between genotypes; \textit{Coverage} the share of held-out plant-days inside the set's $10$-$90\%$ band; and \textit{Persistence} the correlation of a plant's offset from its genotype mean six days apart (\cref{tab:metrics}).
\begin{table}[h]
\centering
\footnotesize
\setlength{\tabcolsep}{3pt}
\begin{adjustbox}{max width=\columnwidth}
\begin{tabular}{lcccccc}
\toprule
 & Rank & Sign (\%) & Size & Betw. & Cov.\ (\%) & Pers. \\
\midrule
Ours & $0.58$ & $\mathbf{96}$ & $0.83$ & $0.59$ & $\mathbf{66}$ & $0.61$ \\
Neural sequence & $0.58^\dagger$ & $90^\dagger$ & $0.51$ & $0.48$ & $59$ & $\mathbf{0.34}$ \\
Diffusion model & $\mathbf{0.62}^\dagger$ & $\mathbf{98}^\dagger$ & $0.85$ & $0.66$ & $50$ & $0.30$ \\
\midrule
Growth curves & $0.57^\dagger$ & $95^\dagger$ & $\mathbf{0.92}$ & $\mathbf{0.55}$ & $58$ & $0.72$ \\
CropCraft & $0.30$ & $70$ & $0.42$ & $0.46$ & $38$ & $0.75$ \\
Demeter & $0.53^\dagger$ & $89$ & $0.88$ & $0.78$ & $24$ & $0.50$ \\
L-system & $0.33$ & $72$ & $0.65$ & $0.75$ & $21$ & $0.61$ \\
\midrule
Real plants (reference) & $0.51$/$0.61$ & $97$ & $1.16$ & $0.53$ & ($80$) & $0.36$ \\
\bottomrule
\end{tabular}
\end{adjustbox}
\caption{Genotype-level comparison (real rank: one plant/mean of three). \textbf{Bold}: closest to real (rank: highest; size: closest to $1$); $^\dagger$: not significantly different from ours.}
\label{tab:genotype}
\vspace{-3mm}
\end{table}

\begin{table}[h]
\centering
\footnotesize
\setlength{\tabcolsep}{3pt}
\begin{adjustbox}{max width=\columnwidth}
\begin{tabular}{lccccccc}
\toprule
 & \multicolumn{7}{c}{$|\Delta H^2|$: heritability difference from real plants ($\downarrow$)} \\
\cmidrule(lr){2-8}
Generator & Height & Count & Length & Droop & Angle & Width & Mean \\
\midrule
Ours & $\mathbf{0.06}$ & $0.12$ & $\mathbf{0.07}$ & $\mathbf{0.01}$ & $\mathbf{0.00}$ & $0.08$ & $\mathbf{0.06}$ \\
Neural sequence & $0.12$ & $\mathbf{0.03}$ & $0.09$ & $0.18$ & $\mathbf{0.00}$ & $0.12$ & $0.09$ \\
Diffusion model & $0.10$ & $0.08$ & $0.11$ & $0.10$ & $0.15$ & $0.24$ & $0.13^*$ \\
\midrule
Growth curves & $0.09$ & $0.29$ & $0.08$ & $0.11$ & $0.02$ & $0.30$ & $0.15$ \\
CropCraft & $0.22$ & $0.07$ & $0.24$ & $0.03$ & $0.09$ & $\mathbf{0.05}$ & $0.12$ \\
Demeter & $0.26$ & $0.26$ & $0.08$ & $0.24$ & $0.29$ & $0.39$ & $0.25^*$ \\
L-system & $0.31$ & $0.31$ & $0.38$ & $0.04$ & $0.01$ & $0.32$ & $0.23^*$ \\
\midrule
Real $H^2$ (reference) & $0.54$ & $0.54$ & $0.59$ & $0.70$ & $0.53$ & $0.29$ & \\
\bottomrule
\end{tabular}
\end{adjustbox}
\caption{Heritability difference $|\Delta H^2|$ from real plants (last row: real $H^2$). \textbf{Best} in bold; $^*$: significantly farther than ours.}
\label{tab:heritability}
\vspace{-3mm}
\end{table}

\begin{figure*}[t]
    \centering
    \includegraphics[width=0.8\textwidth]{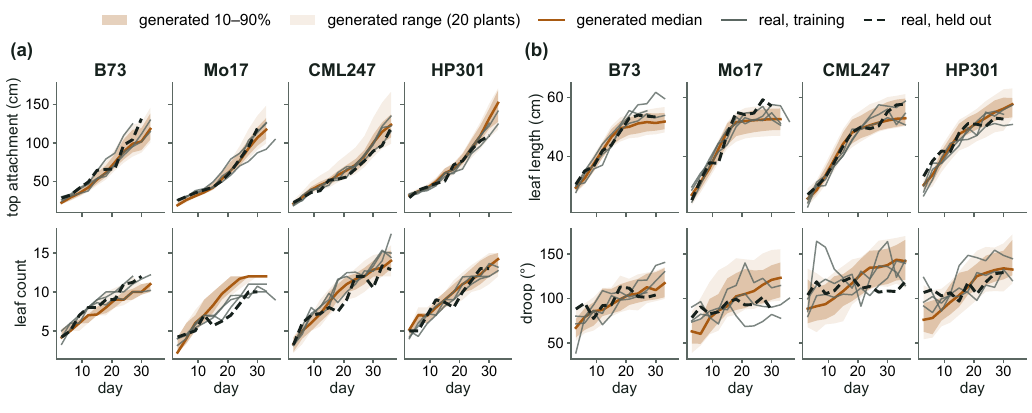}
    \vspace{-3mm}
    \caption{Genotype bands for four genotypes: generated $10$-$90\%$ band and range, and real plants as lines; (a) top attachment and leaf count, (b) leaf length and droop.}
    \label{fig:GenotypeBands}
    \vspace{-3mm}
\end{figure*}
\name genotype means rank the held-out plants at~$0.58$, above a single real plant of the genotype~$0.51$ and below the mean of its three training plants ($0.61$;~\cref{tab:genotype}). The learned models reach $0.58$ and $0.62$ (not significantly different). $96\%$ of clear differences keep their sign, at $0.83$ of their real size, on par with the diffusion model ($98\%$, $0.85$) and growth curves ($95\%$, $0.92$), and the between-genotype share is close to real ($0.59$ vs.\ $0.53$). 
Trait by trait, this share is the broad-sense heritability $H^2$, and ours is the closest to real (mean $|\Delta H^2|$ $0.06$, against $0.09$ for the neural model and $0.12$-$0.25$ for the others; \cref{tab:heritability}), significantly closer than the diffusion model, Demeter, and the L-system. Two limits remain: the spread is too narrow (coverage $66\%$, $80\%$ expected; \cref{fig:TraitDist,fig:GenotypeBands}), and plants don't drift as real plants do (persistence $0.61$ vs.\ $0.36$); growth curves match these statistics but not real scans (FD $22.3$). 

The plants help where real plants are few: with $5$ real training plants, adding~$400$ of ours lowers the $14$- and $21$-day forecast error, relative to carrying the last reading forward, from $0.49$ to $0.35$. A leaf detector trained on $2{,}000$ of ours ties one trained on $12{,}496$ generic synthetic plants on MaizeField3D (F1 $0.884$ vs.\ $0.880$, CI $[-0.012, +0.017]$). On unseen Pheno4D~\cite{schunck_pheno4d_2021} maize ($7$ plants, $49$ scans), it finds more leaves than the generic one (F1 $0.876$ vs.\ $0.815$ at $50$\,mm, CI $[+0.010, +0.117]$), mostly on young plants, but scores lower on collar labels, which count young leaves as stem ($0.614$ vs.\ $0.717$; \cref{Supp:Pheno4D}).
\subsection{Ablations}\label{sec:Ablations}
\vspace{-1mm}
\begin{table}[h]
\centering
\footnotesize
\setlength{\tabcolsep}{3pt}
\begin{adjustbox}{max width=\columnwidth}
\begin{tabular}{lcccc}
\toprule
Version & Trait d. & Checks & FD & $\Delta$FD \\
\midrule
Growth, posture per genotype & $0.919$ & 9/18 & $16.5$ &  \\
+ leaf appearance & $0.927$ & 12/18 & $16.8$ & $+0.3$ \\
+ leaf size by stage & $\mathbf{0.916}$ & \textbf{14/18} & $16.8$ & $0.0$ \\
+ leaf breaks, variation & $0.945$ & \textbf{14/18} & $23.0$ & $+6.2$ \\
+ leaf shape from photos & $1.149$ & 10/18 & $20.7$ & $-2.3$ \\
+ leaf life & $1.048$ & 8/18 & $22.8$ & $+2.0$ \\
+ hanging reach & $1.086$ & 8/18 & $20.2$ & $-2.5$ \\
+ hanging arc & $0.963$ & 11/18 & $11.4$ & $-8.8$ \\
+ leaf outline (first locked) & $0.957$ & 11/18 & $\mathbf{10.2}$ & $-1.3$ \\
+ variation, width & $0.959$ & 8/18 & $11.0$ & $+0.8$ \\
+ genotype means & $0.956$ & 10/18 & $10.7$ & $-0.3$ \\
+ within-genotype spread (final) & $0.966$ & 8/18 & $10.6$ & $-0.1$ \\
\midrule
Real sibling & $0.971$ & 12/18 & $1.6$ &  \\
\bottomrule
\end{tabular}
\end{adjustbox}
\caption{Generator ablation, adding one part at a time (FD on virtual carvings; \cref{tab:generator} uses the rig format, $10.9$).}
\label{tab:gen_abl}
\vspace{-3mm}
\end{table}
We rebuild the generator part by part and score each version by trait distance, FD, and the number of $18$ realism checks passed ($6$ traits $\times$ $3$ stages where the regrowth is no farther from its plant than two real siblings are apart). Per-genotype growth and posture alone produce the match ($0.919$, below a sibling's $0.971$; \cref{tab:gen_abl}), and trait distance and checks peak at leaf size by stage ($0.916$, $14/18$), whose plants look unreal (FD $16.8$). We keep the final version, whose later parts cut FD to $10.6$, mostly through the hanging-leaf arc ($-8.8$), at a trait distance still below a sibling's, since per-plant distance rewards averaging (\cref{sec:GrowthEval}). In the reconstruction, F1 falls by $0.030$ without duplicate-leaf removal, and length error rises by $15$\,mm without the leaf-shape network (\cref{tab:recon_abl}).
\vspace{-1mm}
\section{Conclusion}
\vspace{-1mm}
We introduced a neuro-symbolic reconstruction that turns plant scans into procedural descriptors and a 4D generator, fitted on these reconstructions, that grows new plants of each genotype it was fitted on. Basing synthetic plants on reconstructed real ones yields 4D plants with exact labels, with genotypes ranked and differing about as real genotypes do, on par with the strongest baselines, and with held-out plants grown again follow their real season as closely as real plants. \textbf{Limitations} Our procedural model does not include tassels, and the generator needs fitted parameters; when trained on the other genotypes' mean tables, a genotype ranks at only $0.28$ (\cref{Supp:Unseen}). With three plants per genotype for fitting and one for evaluation, all from one facility and season, generated plants vary less within a genotype than real ones; learned models fitted to our reconstructions match their genotype statistics and forecast growth better from few plants, while our plants look more like real scans. Future work should gather more data, close the gap between synthetic and real scans, and model tassels.

\paragraph{LLM Usage Statement}
We used Claude (Anthropic), through the Claude Code coding assistant, to write and debug code for data processing, reconstruction, generation, evaluation, and rendering; to run experiments under our direction; and to help edit the text and prepare figures. The authors designed the study and experiments, checked the code and results, wrote and revised the paper, and take full responsibility for its content.

{
    \small
    \bibliographystyle{ieeenat_fullname}
    \bibliography{main}
}

\clearpage
\setcounter{page}{1}\renewcommand{\thepage}{S\arabic{page}}
\maketitlesupplementary

\section{Reconstruction evaluation}
\label{Supp:ReconEval}
\Cref{tab:traits} gives the median absolute error of six whole-leaf traits on the leaves each method matches in the sealed test. The detector returns point sets, so we read its traits from the points, and a partly seen leaf yields a short length ($121$\,mm error). Fitting whole \PF leaves gives the lowest length error ($54$\,mm). Skeletons measure angles and tip drop better (tip angle $5.9^\circ$ vs.\ $16.8^\circ$) because they follow the midrib point by point, while our droop curve is smooth.
\begin{table}[h]
\centering
\footnotesize
\setlength{\tabcolsep}{3pt}
\begin{adjustbox}{max width=\columnwidth}
\begin{tabular}{lcccc}
\toprule
Trait & Ours & Det.\ pts & PG + skel. & Skel. \\
\midrule
Length (mm) & $\mathbf{54}$ & $121$ & $70$ & $59$ \\
Base height (mm) & $21$ & $55$ & $\mathbf{17}$ & $38$ \\
Base angle ($^\circ$) & $7.5$ & $13.6$ & $\mathbf{4.5}$ & $12.7$ \\
Azimuth ($^\circ$) & $6.1$ & $9.1$ & $5.3$ & $\mathbf{4.5}$ \\
Tip drop (mm) & $47$ & $53$ & $35$ & $\mathbf{18}$ \\
Tip angle ($^\circ$) & $16.8$ & $29.9$ & $11.3$ & $\mathbf{5.9}$ \\
\midrule
Matched leaves & \textbf{1044} & 1038 & 927 & 998 \\
\bottomrule
\end{tabular}
\end{adjustbox}
\caption{Whole-leaf trait errors on the sealed test (median absolute error).}
\label{tab:traits}
\vspace{-3mm}
\end{table}

Identification depends on the matching threshold (\cref{tab:sealed} uses $75$\,mm). With tassels removed as there, F1 at $50$/$75$/$100$\,mm is $0.875$/$0.916$/$0.931$ for ours, $0.927$/$0.937$/$0.943$ for our proposal network, $0.887$/$0.899$/$0.903$ for PointGroup, $0.882$/$0.886$/$0.900$ for its skeletonized pipeline, and $0.893$/$0.906$/$0.922$ for the plant skeleton. At $50$\,mm the fitted leaves fall behind the point-based methods (recall $90\%$, precision $86\%$): a smooth whole-leaf surface lies farther from the labeled points than the points themselves. From $75$\,mm on, ours is second only to the proposal network.
Field labels cover only what the scanner saw. We therefore capture the $20$ held-out plants, grown by our generator, with the virtual scanner on days $9$ and $18$ and the last day before the tassel, and reconstruct the $60$ scans. Surfaces are compared with $50{,}000$ area-weighted samples above the floor (\cref{tab:chamfer}): accuracy (reconstruction to truth), completeness (truth to reconstruction), their mean (Chamfer), the larger $95$th percentile (HD95), and the F-score at $10$\,mm. Our Chamfer distance is $17.0$\,mm ($95\%$ CI $[15.9, 18.2]$), $12.2$\,mm after rigid alignment, so about $5$\,mm is pose. It grows from $12.8$ to $19.6$\,mm over the season as leaves lengthen and hang; the method misses $7\%$ of the leaves, adds $1.6$ per scan, and shortens hanging leaves by $7.7$\,cm. The carved scan itself scores $8.7$\,mm: it is the observed surface, with no leaves to identify, so no parametric fit can match it, and we score the reconstruction by leaf matching instead.
\begin{table}[h]
\centering
\footnotesize
\setlength{\tabcolsep}{3pt}
\begin{adjustbox}{max width=\columnwidth}
\begin{tabular}{lccccc}
\toprule
Surface & Acc. & Comp. & Chamfer & HD95 & F@10 \\
\midrule
Ours, all 60 scans & $16.0$ & $18.1$ & $17.0$ & $52.2$ & $42$ \\
Ours, rigidly aligned & $\mathbf{11.2}$ & $13.1$ & $12.2$ & $43.8$ & $59$ \\
Virtual scan (input) & $12.0$ & $\mathbf{5.4}$ & $\mathbf{8.7}$ & $\mathbf{38.5}$ & $\mathbf{77}$ \\
\midrule
Ours, day 9 & $12.6$ & $13.1$ & $12.8$ & $35.2$ & $50$ \\
Ours, day 18 & $17.1$ & $20.3$ & $18.7$ & $59.2$ & $38$ \\
Ours, last day & $18.3$ & $20.8$ & $19.6$ & $62.2$ & $38$ \\
\bottomrule
\end{tabular}
\end{adjustbox}
\caption{Surface distances on synthetic scans, where the true plant is known.}
\label{tab:chamfer}
\vspace{-3mm}
\end{table}

On $60$ validation plants ($624$ labeled leaves), we remove one part at a time (\cref{tab:recon_abl}; trait columns: change in mean absolute error on leaves; both versions match, positive = worse without the part). With tassels removed as in \cref{tab:sealed}, the full method scores F1 $0.918$ on these plants, and only duplicate-leaf removal changes identification (F1 $-0.030$, CI $[-0.040, -0.021]$; $0.8$ extra leaves per plant). Without the leaf-shape network, F1 is unchanged, but length, tip drop, and tip angle errors rise by $14.7$\,mm, $16.9$\,mm, and $13.8^\circ$. The other parts change traits by at most $2.3$; placing leaves on detected instances does not help on these plants, and we report the frozen method unchanged.
\begin{table}[h]
\centering
\footnotesize
\setlength{\tabcolsep}{3pt}
\begin{adjustbox}{max width=\columnwidth}
\begin{tabular}{lcccccc}
\toprule
Removed & F1 & $\Delta$F1 & Count & $\Delta$Len. & $\Delta$Drop & $\Delta$Tip \\
\midrule
Full method & $0.918$ &  & $+0.70$ &  &  &  \\
\midrule
$-$ duplicate-leaf removal & $0.888$ & $-0.030$ & $+1.50$ & $-0.1$ & $+0.3$ & $+0.1$ \\
$-$ leaf-shape network & $\mathbf{0.922}$ & $+0.004$ & $+0.82$ & $+14.7$ & $+16.9$ & $+13.8$ \\
$-$ per-leaf fitting & $0.917$ & $-0.001$ & $+0.75$ & $-1.3$ & $+2.3$ & $+0.7$ \\
$-$ leaves in uncovered scan & $0.912$ & $-0.006$ & $\mathbf{+0.43}$ & $+2.0$ & $+2.2$ & $+1.1$ \\
$-$ placing on found leaves & $0.917$ & $-0.001$ & $+0.65$ & $\mathbf{-5.6}$ & $\mathbf{0.0}$ & $\mathbf{-0.9}$ \\
\bottomrule
\end{tabular}
\end{adjustbox}
\caption{Removing one part of the reconstruction at a time ($60$ validation plants, tassels removed as in \cref{tab:sealed}).}
\label{tab:recon_abl}
\vspace{-3mm}
\end{table}

\section{Trait distributions}
\label{Supp:TraitDist}
\begin{figure}[h]
    \centering
    \includegraphics[width=\columnwidth]{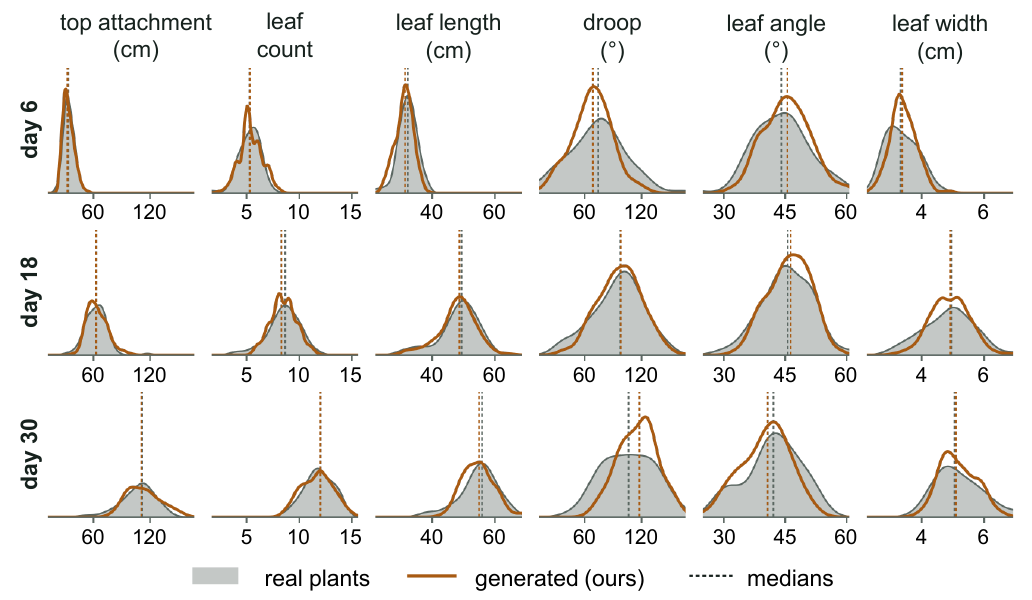}
    \caption{Trait distributions of real (grey) and generated plants (orange) at days 6, 18, and 30.}
    \label{fig:TraitDist}
    \vspace{-3mm}
\end{figure}
\Cref{fig:TraitDist} compares the $80$ real and $400$ generated plants on days $6$, $18$, and $30$. Medians differ by less than $3\%$ for top attachment and leaf length and by at most half a leaf in leaf count. Droop is narrower than real on days $6$ and $30$, and late droop is $10^\circ$ higher (median $116^\circ$ vs.\ $106^\circ$). Per genotype (\cref{fig:GenotypeBands}), the generated $10$-$90\%$ band holds $66\%$ of the held-out plant-days instead of $80\%$.
\section{Generator details}
\label{Supp:Generator}
CMA-ES fits, per genotype, $22$ of the L-system's $37$ coefficients: leaf emission (emission interval, lower and upper plastochron scales, total phytomers, apex phase), organ growth (organ and leaf expansion times, internode length and its curve power, future leaf length with its lower, upper, and flag-leaf scales, leaf curve power), the stem's observed growth (duration and factor, observed leaf duration, lower and upper leaf residual factors), and leaf life (lifespan, senescence duration, abscission delay); two parameters we add for the start of leaf shedding (share and day) are fitted with them, from the best point of a coarse grid. The other $15$ of the $37$ keep the L-system's original per-genotype profiles. Final leaf shapes are traced automatically: the rig's per-leaf skeleton labels each leaf in each side view, the trace follows the skeleton from the stem to the hanging tip in the photo, and the profile is fitted with the leaf's native parameters and matched to its reconstructed leaf. Only the last two scans of the $60$ training plants are traced; no held-out photo is used. The last step first corrects each genotype's means: on every $3$rd day from day $9$ to $36$, the generator's $20$ new plants of a genotype and its $3$ training plants, measured alike, give the difference of their mean angle and droop and the ratio of their mean width, leaf length, and top attachment, smoothed over $3$ such days; every leaf of every generated plant of the genotype is then shifted (angle, droop) or scaled (width, length, stem spacing) by it, ramped in from $0$ on day $0$ and held after day $36$. Leaf count, set by the L-system, is not corrected, and droop keeps the generator's overall level (the photo-traced leaves hang more than reconstructions see), so only each genotype's departure from it is applied. It then adds the within-genotype variance the training plants show beyond the generator's, pooled over genotypes and days $9$ to $36$: one lasting offset per plant for top attachment, leaf length, and width (log standard deviations $0.016$, $0.037$, $0.098$), ramped in as the correction, and an Ornstein-Uhlenbeck drift with a $3$-day correlation time for angle and droop ($3.1^\circ$, $7.3^\circ$).
\section{Unseen genotypes}
\label{Supp:Unseen}
The generator reads a genotype only as a key into its fitted tables. To test a genotype it was not fitted on, we grow each of the $20$ genotypes with tables that never saw it: the equal-weight mean of the other $19$ genotypes' tables (numbers and curves averaged, measured samples averaged through their quantiles, photo leaf shapes pooled), with the same real seedlings, seeds, and generator as the paper's plants, and the mean of the other genotypes' mean corrections. With a genotype's own tables, this setup reproduces the paper's plants file for file. Parts fitted on all $60$ training plants together (shared offsets, spreads, bias corrections) still include the left-out genotype's three plants ($5\%$ of their data); we do not refit them, so $0.28$ may overstate how a truly unseen genotype ranks. With the others' mean tables, rank falls from $0.58$ to $0.28$ (difference $-0.30$, CI $[-0.41, -0.19]$), same sign from $96\%$ to $68\%$, size from $0.83$ to $0.17$, the between-genotype share from $0.59$ to $0.24$ (real $0.53$), and mean $|\Delta H^2|$ rises from $0.06$ to $0.29$. The first scan alone thus keeps part of the genotype's signal, but most of it comes from the fitted tables: the generator does not predict an unseen genotype.
\section{Baseline generators and metrics}
\label{Supp:Baselines}
Every baseline is fitted on the same $60$ training plants, starts from the same first scan (regrowth: the held-out plant's, $5$ seeds; new plants: a training seedling, $20$ per genotype), and runs on the same scan days. Its output is written as a \PF descriptor by the same writer, meshed by the same engine, rested on the ground, and captured by the same virtual scanner as ours, so every generator is scored in the same representation. The baselines were trained once with the settings below; none was tuned on held-out plants.
\begin{itemize}
\item \textbf{Neural sequence model.} An autoregressive GRU (hidden size $128$) over the top $16$ leaf ranks, each with height, log length, log width, angle, droop, droop exponent, side bend, and azimuth (sine, cosine), plus which ranks are present. It reads the state, the time to the next scan, the season day, and a learned genotype embedding ($8$ dimensions), and predicts the next state (presence per rank; a Gaussian mean and spread per feature). Trained with teacher forcing (AdamW, learning rate $2\cdot10^{-3}$, $1{,}500$ epochs); a plant is sampled day by day from its first scan.
\item \textbf{Diffusion model.} A denoising diffusion model ($200$ steps, clean-sample prediction; an MLP with $3$ layers of $2{,}048$ units, a linear skip, and a learned genotype embedding) over whole seasons: days $0$-$36$ every $2$ days $\times$ the top $14$ leaf ranks $\times$ $7$ traits, plus a leaf-present channel ($100$k steps, AdamW $10^{-3}$, cosine schedule). A plant is sampled with its day-$0$ slice inpainted from its first scan.
\item \textbf{Growth curves.} The plant-science standard: per plant, logistic curves for visible leaf count and top height; a genotype's curve is its plants' mean, and a new plant's is drawn around it with the pooled plant-to-plant covariance (random effects). Each rank's traits are the genotype's mean at that rank and day, plus a constant per-plant offset drawn from the pooled spread.
\item \textbf{CropCraft}~\cite{zhai_cropcraft_2024}. Its maize procedural model is fitted by Bayesian optimization of Chamfer distance to the rig's carved scan every $3$ days of each training plant. Per genotype, each parameter follows the mean of its training plants' curves, and a plant keeps a constant offset drawn from the training plants' spread. We changed it only in its favor: metric units instead of unit-size clouds, the leaf plane set from the scan, the Chamfer distance read on the model's surface, and a corrected template leaf area.
\item \textbf{Demeter}~\cite{cheng_demeter_2025}. Its maize leaf model is fitted to the same scans, grown as CropCraft from per-genotype mean curves; each day's decoded leaf surfaces are averaged, since averaging its coefficients broke leaves.
\item \textbf{L-system.} The hand-built maize L-system our generator starts from, with its own calibration.
\end{itemize}
Genotype enters the learned models as an embedding, the fitted plant models as per-genotype parameter curves, and ours as per-genotype tables.
\begin{table*}[t]
\centering
\footnotesize
\setlength{\tabcolsep}{4pt}
\begin{tabular}{llp{0.62\textwidth}l}
\toprule
Level & Metric & Definition & Ideal \\
\midrule
Plant & Distance & Mean over $10$ pre-tassel days of the rank-paired leaf cost: mean $|\Delta|$ over the seven traits $\mathcal{K}$, each divided by its robust spread over real leaves & real sibling ($0.97$) \\
 & Regrowth & Distance from a held-out plant regrown from its first scan to its real season & low \\
 & Variety & Distance between two new plants of the same genotype & real ($0.97$) \\
 & Newness & Distance from a new plant to the nearest training plant & real ($0.89$) \\
 & Recognition & Plant-day accuracy on held-out real plants of a genotype classifier trained on the set's new plants & real ($42\%$) \\
 & FD & Fr\'echet distance to the $975$ real held-out scans in a frozen feature space & low \\
 & Checks & Trait $\times$ stage cells ($6 \times 3$) where the regrowth is no farther from its plant than two real siblings & $18$ \\
\midrule
Genotype & Rank & Spearman correlation over genotypes of generated vs.\ held-out genotype means, per trait and day & high \\
 & Sign & Share of clear genotype differences (real difference above twice its standard error) whose generated difference has the same sign & high \\
 & Size & Slope of generated against real differences over the clear pairs & $1$ \\
 & Between-genotype share & One-way ANOVA share of variance between genotypes; per trait, the broad-sense heritability $H^2$ & real ($0.53$) \\
 & Coverage & Share of held-out plant-days inside the set's per-genotype $10$-$90\%$ band & $80\%$ \\
 & Persistence & Correlation of a plant's offset from its genotype mean six days apart & real ($0.36$) \\
\bottomrule
\end{tabular}
\caption{Generator metrics. Genotype-level metrics use $20$ new plants per genotype, the six traits, every $3$ days from day $3$ to $36$.}
\label{tab:metrics}
\end{table*}

\paragraph{Scan realism intervals} In the learned features of \cref{tab:generator}, each baseline's FD minus ours (the difference of the reported values; paired plant bootstrap, $2{,}000$ draws) is $+3.7$ $[-1.3, +7.7]$ for the diffusion model, $+6.5$ $[+2.1, +10.4]$ for the neural sequence model, $+7.1$ $[+1.7, +12.2]$ for the L-system, $+10.9$ $[+5.1, +17.8]$ for growth curves, $+15.9$ $[+9.0, +23.9]$ for Demeter, and $+24.6$ $[+14.4, +38.4]$ for CropCraft; only the diffusion model's interval includes $0$.
\paragraph{Scan realism without learned features} The FD of \cref{tab:generator} uses a frozen leaf detector trained on random procedural plants of the \PF engine. As a check, we also compute it on a learning-free shape descriptor of each $8{,}192$-point scan ($159$ values): histograms of height, distance from the stem axis, both jointly, and pairwise point distances, and of the local linearity, planarity, scattering, and normal direction of $1{,}024$ points, plus the plant's height and radius. Each value is divided by its standard deviation over all sets. Real siblings are closest ($29$), then our reconstructions of the real plants ($43$) and ours ($49$); the diffusion model ($73$, difference from ours $+24$, CI $[+3, +33]$), the neural sequence model ($87$, $+38$ $[+20, +43]$), growth curves ($90$), Demeter ($92$), CropCraft ($163$), and the L-system ($396$) follow, and every replay baseline is farther than ours ($68$-$84$). A first version that divided by the real set's spread failed its own check (real siblings farther than every generator) because some values barely vary across real scans; we report the corrected version.
\paragraph{Statistics} Intervals resample plants ($2{,}000$ draws) or genotypes ($1{,}000$ draws), and differences between methods are paired. The real $H^2$ uses the $4$ real plants per genotype, and the generated one $20$; drawing $4$ generated plants per genotype ($200$ draws) leaves every gap unchanged within $0.004$ (ours $0.053$, neural $0.093$, diffusion $0.132$), so the different sample sizes do not drive \cref{tab:heritability}. With a Holm correction across the six baselines, ours stays significantly closer to the real $H^2$ than Demeter, the L-system (adjusted $p=0.006$), and the diffusion model ($p=0.036$), and the other gaps remain not significant. All experiments ran on one PC (AMD Ryzen 7 9800X3D, $32$\,GB RAM, NVIDIA RTX 5090). The same correction in each column of \cref{tab:genotype} leaves every $^\dagger$ unchanged (rank and sign: every significant difference has adjusted $p \le 0.015$).
\section{Replaying the training plants}
\label{Supp:Replay}
Four baselines make no new plants but replay the $60$ training plants: the genotype's median plant, per-rank resampling of the training plants' leaves, a mix of the three real seasons, and a copy of one training plant (\cref{tab:replay}). They match the genotype statistics best (rank $0.61$-$0.62$, the level of the three training plants' mean, $0.61$; signs $99$-$100\%$), since they reproduce the plants those statistics come from. Distance alone favors them too: the median plant comes closer to a real season than a real sibling ($0.74$ vs.\ $0.97$) but has little variety ($0.32$), and a copy has no newness. On heritability and scan realism, they are farther from real plants than ours (mean $|\Delta H^2|$ $0.15$-$0.38$ vs.\ $0.06$; FD $11.9$-$16.2$ vs.\ $11.4$).
\begin{table}[h]
\centering
\footnotesize
\setlength{\tabcolsep}{3pt}
\begin{adjustbox}{max width=\columnwidth}
\begin{tabular}{lcccccccc}
\toprule
 & $\Delta$Dist. & $\Delta$Var. & $\Delta$New. & $\Delta$Rec. & FD & Rank & Sign (\%) & $|\Delta H^2|$ \\
\midrule
Ours & $0.01$ & $0.14$ & $0.01$ & $8$ & $11.4$ & $0.58$ & $96$ & $0.06$ \\
\midrule
Median plant & $0.23$ & $0.65$ & $0.35$ & $4$ & $16.2$ & $0.62$ & $99$ & $0.38$ \\
Resampling & $0.09$ & $0.16$ & $0.19$ & $1$ & $12.3$ & $0.61$ & $99$ & $0.22$ \\
Season mixing & $0.21$ & $0.40$ & $0.39$ & $1$ & $14.6$ & $0.61$ & $100$ & $0.28$ \\
Copy of a plant & $0.06$ & $0.29$ & $0.89$ & $0$ & $11.9$ & $0.61$ & $100$ & $0.15$ \\
\bottomrule
\end{tabular}
\end{adjustbox}
\caption{Replay baselines with the measures of \cref{tab:generator,tab:genotype,tab:heritability}.}
\label{tab:replay}
\vspace{-3mm}
\end{table}

\section{Leaf detection on Pheno4D}
\label{Supp:Pheno4D}
Pheno4D~\cite{schunck_pheno4d_2021} gives $49$ labeled point clouds of $7$ maize plants over $12$ days, in two labelings: Leaf Tip, where every visible leaf has its own label, as MaizeField3D counts leaves, and Leaf Collar, where only leaves with a visible collar do, and younger leaves share the stem's label. No detector was trained, validated, or tuned on it, and the rules (arms, labelings, the $50$\,mm threshold, chosen for the small leaves of young plants, and the comparisons) were fixed before any prediction. Soil points are removed by the soil label, the same for every detector, and leaves are matched as in \cref{sec:ReconstructionEval}. On Leaf Tip labels, training on $2{,}000$ of our plants beats the generic corpus (F1 $+0.060$, $95\%$ plant-bootstrap CI $[+0.010, +0.117]$), and more with real scans added to both ($+0.134$ $[+0.090, +0.182]$; \cref{tab:pheno4d}). The gain is mostly on plants with at most three leaves (recall $74\%$ vs.\ $50\%$, F1 $0.808$ vs.\ $0.667$; $0.899$ vs.\ $0.863$ on older plants; this split was made after scoring). The detector trained on $400$ of our plants finds almost every leaf but draws extra ones, $252$ for $188$ labeled (recall $97\%$, precision $73\%$; F1 $0.832$, $+0.016$ $[-0.022, +0.062]$). Adding real greenhouse scans makes the generic detector conservative on these small plants: it draws $116$ leaves (recall $62\%$, precision $100\%$; F1 $0.763$ vs.\ $0.815$). On collar labels, where young leaves count as false, all our detectors perform worse than the generic one (F1 $0.614$ vs.\ $0.717$, $-0.103$ $[-0.145, -0.067]$).
\begin{table}[h]
\centering
\footnotesize
\setlength{\tabcolsep}{3pt}
\begin{adjustbox}{max width=\columnwidth}
\begin{tabular}{lcccc}
\toprule
 & \multicolumn{3}{c}{Leaf Tip labels ($188$ leaves)} & Collar ($92$) \\
Training data & Rec.\ (\%) & Prec.\ (\%) & F1 & F1 \\
\midrule
Generic synthetic (12{,}496 plants) & $72.9$ & $92.6$ & $0.815$ & $0.717$ \\
Ours, 400 plants & $\mathbf{97.3}$ & $72.6$ & $0.832$ & $0.529$ \\
Ours, 2{,}000 plants & $89.9$ & $85.4$ & $0.876$ & $0.614$ \\
Generic + real & $61.7$ & $\mathbf{100.0}$ & $0.763$ & $\mathbf{0.760}$ \\
Ours (2{,}000) + real & $85.6$ & $94.2$ & $\mathbf{0.897}$ & $0.669$ \\
\bottomrule
\end{tabular}
\end{adjustbox}
\caption{Leaf detectors on Pheno4D maize ($50$\,mm). Collar labels omit young leaves.}
\label{tab:pheno4d}
\vspace{-3mm}
\end{table}

\section{Leaf tracking}
\label{Supp:Tracking}
Pheno4D's Leaf Tip labels keep each leaf's identity from its first appearance, so they also score tracking. With rules fixed before any prediction, we reconstruct each of the $49$ clouds with the frozen method exactly as on the sealed MaizeField3D test (soil removed by its label, $100$k points), track each plant's scans with the tracker of \cref{sec:Tracking} unchanged, and match fitted to labeled leaves per scan as in \cref{Supp:Pheno4D} ($50$\,mm). Seven of the $49$ fits fail, all on seedlings $3$-$6$\,cm tall, and count as scans with no leaves; overall the method finds $61\%$ of the labeled leaves at $91\%$ precision. Of the $70$ cases where a labeled leaf is found in two consecutive scans, the tracker keeps the same track in $74\%$ ($95\%$ plant-bootstrap CI $[53, 88]\%$; $22.6$ identity switches per $100$ sightings; IDF1 $0.54$ $[0.39, 0.66]$). Numbering leaves from the base, which is how Pheno4D numbers them when no leaf is missed, keeps $60\%$ $[50, 74]\%$ (IDF1 $0.47$). These plants are young, small, and scanned every two days rather than daily, so few leaves are seen in the three scans a track needs; the facility plants are scanned near-daily ($47$-$61$ scans per plant).
\paragraph{Facility-like sequences} The facility scans carry no leaf identities, so we run the facility pipeline end to end on generated plants, whose leaves keep their identity every day. With rules fixed before any reconstruction, we take the regrowths of the held-out plants of three genotypes (B104, F7, R229; $33$, $19$, and $32$ scans: the real plants' near-daily scan days before the tassel, where the generator stops, out of $51$, $49$, and $50$), capture each day with the virtual scanner, reconstruct the $84$ scans with the frozen method, and track them with the tracker of \cref{sec:Tracking} unchanged; per scan, visible leaves are matched one to one on attachment height and azimuth ($8$\,cm, $45^\circ$), as for the $60$ synthetic scans of \cref{Supp:ReconEval}. This differs from the $50$\,mm surface criterion on Pheno4D, which has no attachment labels, so the two tracking rates are not directly comparable. All $84$ fits succeed and find $94\%$ of the visible leaves at $84\%$ precision. Of the $654$ cases where a leaf is found in two consecutive scans, the tracker keeps the same track in $83\%$ ($80$-$90\%$ per plant; $16.5$ identity switches per $100$ sightings; IDF1 $0.72$), against $56\%$ for numbering leaves from the base (IDF1 $0.36$). These plants are generated, so their scans are cleaner than real ones, and three plants give no interval; the result shows that near-daily sequences make tracking much easier than Pheno4D's, not its exact accuracy on real facility plants.
\section{Ideotype generation}
\label{Supp:IdeotypeEval}
\begin{figure}[h]
    \centering
    \includegraphics[width=0.9\columnwidth]{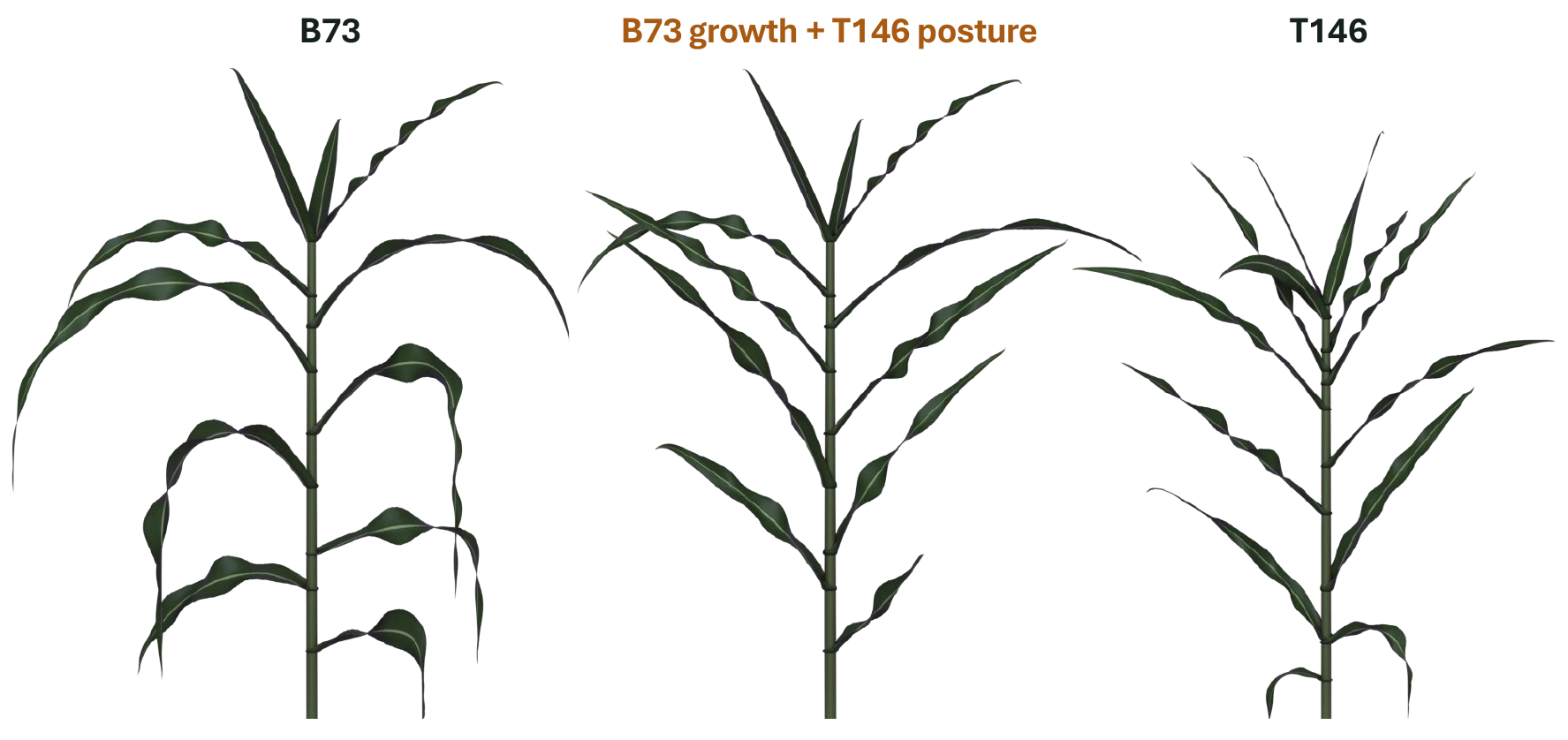}
    \caption{A designed genotype: B73, B73's growth with T146's leaf posture, and T146, on day 27 with the same camera and scale.}
    \label{fig:IdeotypeGen}
    \vspace{-3mm}
\end{figure}
\begin{figure}[h]
    \centering
    \includegraphics[width=0.9\columnwidth]{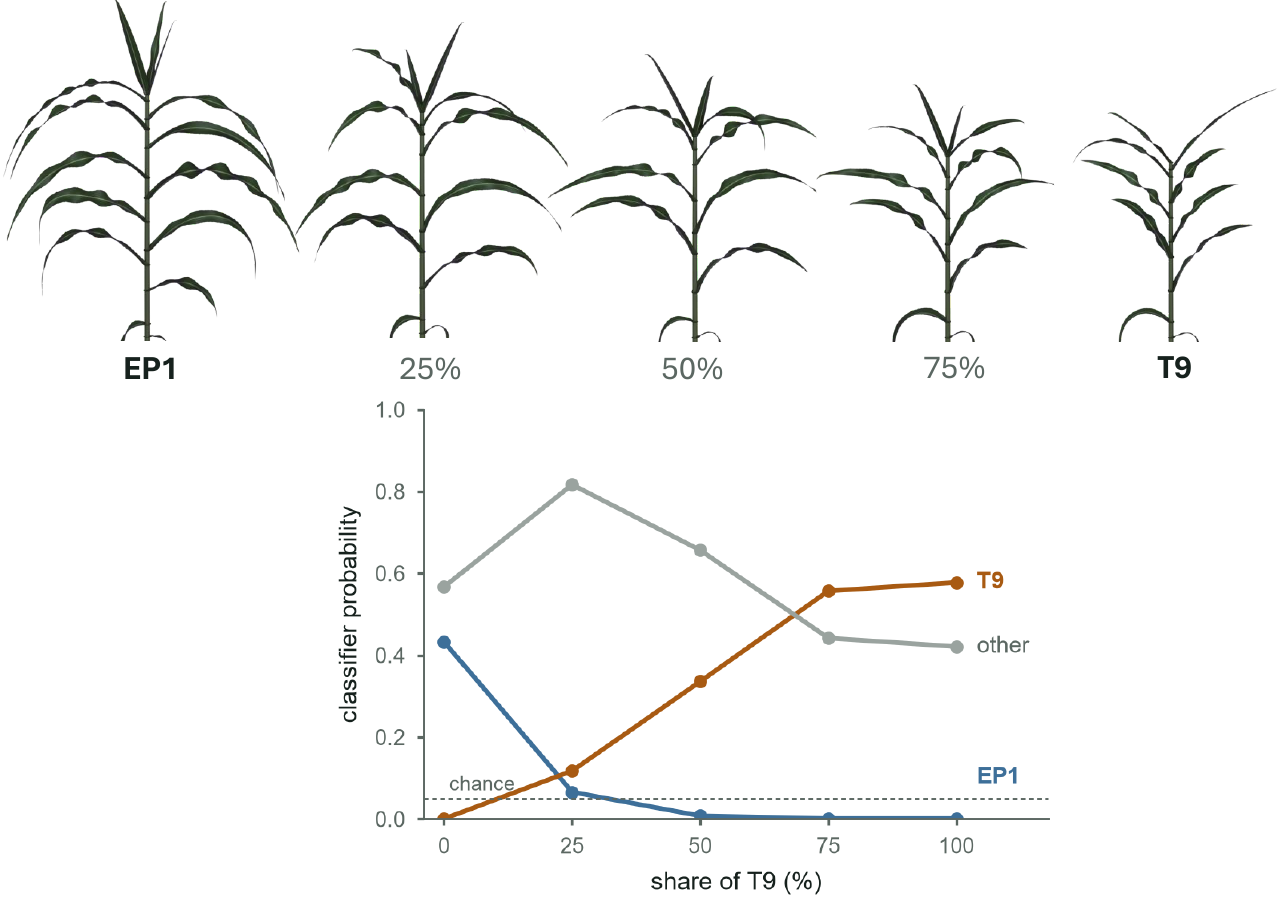}
    \caption{Genotype as a control. Up: one seedling grown with EP1's and T9's tables mixed in steps of 25\% (same seed, last day). Down: a classifier trained on the 80 real plants reads 12 plants per mix; T9's probability rises, and EP1's falls as the share of T9 grows.}
    \label{fig:GenotypeInterpolation}
    \vspace{-3mm}
\end{figure}

The generator uses a genotype only to look up its fitted tables $T_g$, so a new genotype is described as a new set of table entries. Genotypes $A$ and $B$ are linearly interpolated with weight $w$ as:
\begin{equation}
T_{A \oplus_w B}=\mathrm{lerp}(A,B,w).
\label{eq:blend}
\end{equation}
We interpolate lists of measured values through their percentiles, and we select shapes from both genotypes in proportion. A designed genotype $A \rightarrow B$ takes its growth from~$T_A$ and its posture from~$T_B$. The genotype key thus works as a control. No such plants were grown, so this shows control, not realism. Blending EP1 into T9 (\cref{fig:GenotypeInterpolation}) moves the generated plants from $0.15$ to $0.89$ of the way along the real EP1-to-T9 difference, and a classifier trained on the $80$ real plants follows: P(EP1) falls from $72\%$ to $1\%$ and P(T9) rises from $0\%$ to $52\%$. B73's growth with T146's posture (\cref{fig:IdeotypeGen}; $20$ plants, days $\geq 24$) keeps B73's height, leaf count, length, and width, while droop moves $79\%$ of the way to T146 ($72\%$ in reverse); it stops short because it also follows leaf length and age, which stay with the growth donor. Leaf angle differs by only $3.5^\circ$ between the two generated genotypes, and both designed genotypes stay within $2.5^\circ$ of them.

\end{document}